\documentclass[11pt]{article}

\usepackage[preprint]{acl}

\usepackage{microtype}
\usepackage[english]{babel}
\usepackage{times}
\usepackage{latexsym}
\newcommand{\bnword}[1]{\raisebox{-0.32em}{\includegraphics[height=1.27em]{words/bn#1.pdf}}}
\usepackage{amsmath,amssymb}
\usepackage{graphicx}
\usepackage{booktabs}
\usepackage{array}

\newcommand{\entry}[1]{\texttt{\small #1}}
\newcommand{\core}{\textsc{Core}}
\newcommand{\ext}{\textsc{Extended}}
\newcommand{\full}{\textsc{Full}}
\title{BanglaGram: A Large-Scale Machine-Checked Resource\\for Bengali Grammar in Lean 4}

\author{Mohd. Ruhul Ameen \\
  Department of Computer Science, The University of Manchester, UK \\
  \texttt{mohdruhul.ameen@postgrad.manchester.ac.uk}}
\hypersetup{pdfauthor={Mohd. Ruhul Ameen},pdftitle={BanglaGram: A Large-Scale Machine-Checked Resource for Bengali Grammar in Lean 4}}

\begin{document}
\maketitle

\begin{abstract}
A proof can establish a property of a Bengali word form while leaving its grammatical restrictions unspecified. BanglaGram links 2,098 entries from two Bengali grammar textbooks to Lean~4 definitions, theorems and proofs. Each entry records its source page and the passage it formalizes. All 2,098 modules compile. An audit of the 1,953 entries accepted during construction found no proof dependencies on Lean's placeholder axiom. A second automated evaluation compared the modules directly with the reconstructed pages and target passages, withholding intermediate specifications and earlier judgments. Of the 1,953 accepted entries, 1,147 (58.7\%) passed this evaluation. The evaluator classified 632 of the remaining 806 as partial matches. These results distinguish proof validity from coverage of the source passage. Both evaluations used the same model family, and no human reference judgments were collected.
\end{abstract}

\section{Introduction}
\label{sec:intro}

The Bengali prefix \bnword{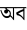} (\textit{aba}) appears in words such as \bnword{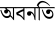} (\textit{abanati}, `decline'). A grammar textbook introduces it by listing its meanings, the bases it joins and some example words. Suppose we want to turn this passage into a theorem and prove it. What should the theorem say?

\begin{figure}[t]
\centering
\includegraphics[width=\linewidth]{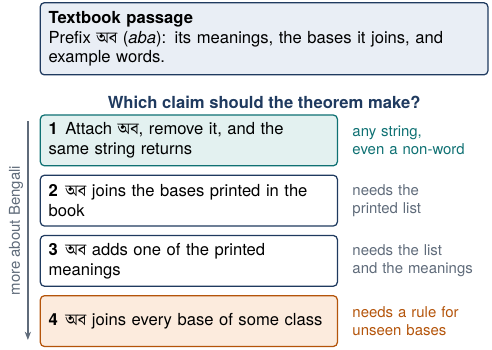}
\caption{One passage can lead to four different theorems. The easiest one to prove says the least about Bengali.}
\label{fig:claims}
\end{figure}

Figure~\ref{fig:claims} shows four possible answers. The first is about strings. If we attach \bnword{1} to a string and then remove it, we get the same string back. This is true and easy to prove. But it holds for any string, even one that is not a Bengali word. It does not say which bases take the prefix. It does not say what the prefix means. If this were the only theorem, the proof would be correct and most of the passage would be missing.

Lean~4 checks whether a theorem follows from its definitions \citep{demoura2021lean}. Determining whether those definitions capture the intended linguistic generalization requires separate evidence. Work on autoformalization has shown that language models can translate mathematical prose into formal statements \citep{wu2022autoformalization}. Grammar textbooks present a particular challenge because a single passage can combine a general rule, lexical restrictions and examples.

BanglaGram links Bengali textbook passages to individually checkable Lean~4 modules. Each entry records the formal proof and the evidence for correspondence with its source. We ask three questions.

\begin{description}
\setlength{\itemsep}{0pt}
\item[RQ1] How many candidate entries yield checked Lean proofs?
\item[RQ2] How often does a second reading agree that the theorem matches the passage?
\item[RQ3] Can the theorems tell a right example from a wrong one?
\end{description}

BanglaGram gives researchers a set of formal statements about Bengali grammar in which every statement can be traced to its source. We show that a compiled proof is not enough reason to trust such a statement. We also show where the match with the textbook breaks most often, so later work knows what to check first.

\section{Related Work}
\label{sec:related}

\begin{table*}[t]
\centering\small
\begin{tabular*}{\textwidth}{@{\extracolsep{\fill}}llll@{}}
\toprule
Work & Language & What one item is & Formal tool \\
\midrule
\citet{faridee2009bengali} & Bengali & a word and its analysis & finite-state analyser \\
\citet{islam2012hpsg} & Bengali & a sentence structure & HPSG \\
\citet{rakib2025bangla} & Bengali & a generated description & Grammatical Framework \\
\citet{majumdar2022pud} & Bengali, Magahi & a parsed sentence & dependency treebank \\
\citet{bhattacharyya2025bangla} & Bengali & a sentence with an error & --- \\
\midrule
\citet{chatzikyriakidis2016assistants} & general & a semantic analysis & Coq \\
\citet{linglib} & general & a result from the literature & Lean 4, shared definitions \\
\citet{gordon2023trustworthy} & English fragment & a program specification & Lean \\
\midrule
\textbf{BanglaGram} & \textbf{Bengali} & \textbf{a textbook passage} & \textbf{Lean 4, local definitions} \\
\bottomrule
\end{tabular*}
\caption{BanglaGram and the work closest to it. BanglaGram takes the textbook passage as its unit and keeps a link from each theorem back to that passage.}
\label{tab:related}
\end{table*}

\paragraph{Bengali grammar in programs and data.}
Bengali grammar has been written as programs in several ways. \citet{faridee2009bengali} built a finite-state analyser for word forms. \citet{islam2012hpsg} described sentence structure in a constraint-based grammar. \citet{rakib2025bangla} wrote a Bangla resource grammar in Grammatical Framework \citep{ranta2004gf} and used it to generate text. Other work provides data, such as a treebank \citep{majumdar2022pud} and a set of grammatical errors in twelve classes \citep{bhattacharyya2025bangla}. In all of these the unit is a word or a sentence (Table~\ref{tab:related}). A textbook rule is a different unit. It states a condition, a result and often an exception.

\paragraph{Linguistics in proof assistants.}
Proof assistants can check such statements. \citet{chatzikyriakidis2016assistants} used Coq to study the meaning of natural language sentences. Linglib states results from the linguistics literature in Lean~4 over shared definitions, so that different accounts can be compared \citep{linglib}. BanglaGram makes the opposite choice. Each entry has its own small set of definitions. This makes one entry easy to check alone. The cost is that two entries cannot be compared until someone connects their definitions.

\paragraph{From text to formal statements.}
Someone must still turn the prose into a formal statement. \citet{gordon2023trustworthy} did this inside Lean for a fragment of English, with a certificate for each reading. Language models can do it for free text, and have been tested mostly on mathematics \citep{wu2022autoformalization,weng2025survey}. There, checking by hand that a formal statement keeps the original meaning does not scale, and automated checks have been proposed \citep{lu2025formalalign}. We also use a language model as the checker. In chat benchmarks, model judges can agree with human preferences \citep{zheng2023judging}, and separate experiments have documented a preference for their own outputs \citep{panickssery2024evaluators}. We use agreement as a selection criterion. Its accuracy for Bengali grammar remains unknown.

\section{The BanglaGram Resource}
\label{sec:resource}

\begin{figure*}[t]
\centering
\includegraphics[width=\textwidth]{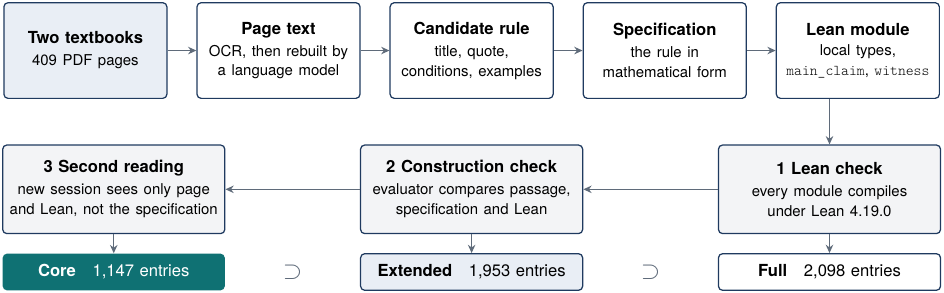}
\caption{From textbook page to checked entry. Each check gives a smaller collection. Lean does check 1. A language model does checks 2 and 3.}
\label{fig:pipeline}
\end{figure*}

Figure~\ref{fig:pipeline} shows how a textbook page becomes an entry. The top row builds the entry. The bottom row checks it.

\subsection{Sources}

The corpus covers 409 PDF pages from two textbooks. The identifier \texttt{SSC} denotes the 2011 reprint of \textit{Bangla Dwitiyo Patra}, course SSC~2601 \citep{kabir2001bangla}, with 191 pages. The identifier \texttt{2026} denotes the 218-page grammar and composition textbook for grades nine and ten \citep{nctb2025bangla}. The board revised it in October 2025 for the 2026 school year. Page numbers refer to positions in each PDF. A language model reconstructed the OCR text and candidate rules were extracted automatically. A page could yield multiple candidates or none.

Extraction yielded 2,121 candidates. For 23 of them the evidence was not enough to write a formal statement. The other 2,098 are the entries of BanglaGram (Table~\ref{tab:collections}). Two entries can describe the same rule, so the counts refer to entries.

\begin{table}[t]
\centering\small
\begin{tabular*}{\linewidth}{@{\extracolsep{\fill}}lrrr@{}}
\toprule
 & \full & \ext & \core \\
\midrule
SSC (191 pages) & 1,175 & 1,102 & 658 \\
2026 (218 pages) & 923 & 851 & 489 \\
\midrule
All entries & \textbf{2,098} & \textbf{1,953} & \textbf{1,147} \\
\midrule
Pages covered & 240 & 235 & 212 \\
Distinct excerpts & 2,095 & 1,950 & 1,145 \\
\midrule
Compiles in Lean & yes & yes & yes \\
Accepted in construction & some & yes & yes \\
Passes second reading & some & some & yes \\
\bottomrule
\end{tabular*}
\caption{The three collections. Each one is a subset of the one to its left.}
\label{tab:collections}
\end{table}

\subsection{What an Entry Contains}

Table~\ref{tab:record} lists the parts of an entry. The two central parts are a theorem, \entry{main\_claim}, and a second statement, \entry{witness}. The witness can show a concrete case, for example that a listed word belongs to a class. For entry $i$ with local definitions $\Gamma_i$, Lean checks two proofs:
\[
 \Gamma_i\vdash p_i : P_i
 \qquad\text{and}\qquad
 \Gamma_i\vdash w_i : W_i ,
\]
where $P_i$ is the main claim and $W_i$ is the witness.

Both can be proved while the entry still says very little. Consider a rule of the form
\[
 \forall x\in D,\quad C(x)\rightarrow E(x).
\]
If no $x$ satisfies the condition $C$, the rule is true but empty. Lean accepts it. This is why the later checks look at content as well as proofs.

\begin{table}[t]
\centering\small
\begin{tabular*}{\linewidth}{@{\extracolsep{\fill}}lll@{}}
\toprule
Part & What it holds & Checked by \\
\midrule
Source & book, page, excerpt & text match \\
Specification & rule in math form & evaluator \\
Definitions & types and functions & evaluator \\
\entry{main\_claim} & theorem and proof & Lean \\
\entry{witness} & second statement, proof & Lean \\
Audit & axioms used & Lean \\
Judgments & both readings & --- \\
\bottomrule
\end{tabular*}
\caption{Parts of one entry. Lean checks the proofs. It cannot check the link between the excerpt and the definitions.}
\label{tab:record}
\end{table}

\subsection{Three Collections}

During construction, an automated evaluator compared the passage with the specification, and the specification with the Lean code. If an entry was not accepted, it could be written again. We kept the first accepted version and then froze the collection.

\full{} has all 2,098 entries. \ext{} has the 1,953 accepted entries. The other 145 are still in \full{}, so readers can see what was rejected. \core{} has the entries of \ext{} that also pass the second reading in Section~\ref{sec:setup}.

\section{What the Theorems Say}
\label{sec:examples}

\begin{figure*}[t]
\centering
\includegraphics[width=\textwidth]{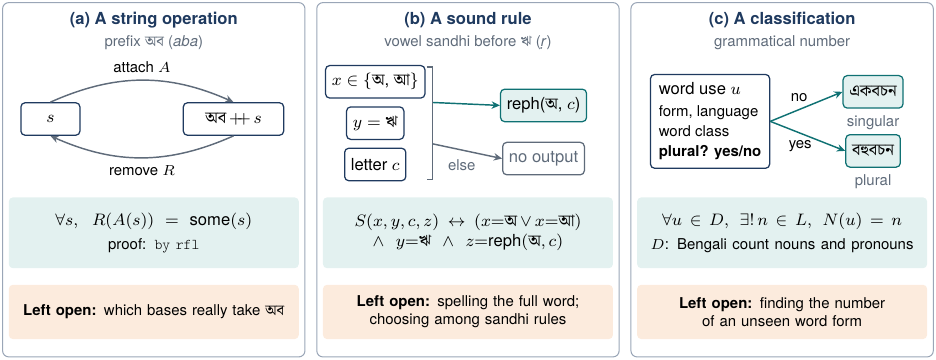}
\caption{Three \core{} entries (\entry{ssc-85-7}, \entry{ssc-24-5} and \entry{2026-77-2}). Green boxes show what is proved. Orange boxes show what the theorem does not claim. \bnword{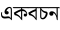} (\textit{ekabacana}) and \bnword{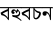} (\textit{bahubacana}) are the Bengali terms for singular and plural.}
\label{fig:examples}
\end{figure*}

Figure~\ref{fig:examples} shows three entries with three kinds of claim.

\paragraph{A string operation.} This is the prefix from Section~\ref{sec:intro}. $A$ attaches \bnword{1} and $R$ removes it. The full proof in Lean is short:
\begin{quote}\begin{minipage}{\linewidth}\small\ttfamily\raggedright
theorem remove\_attach\\
\quad (s : List Char) :\\
\quad removePrefix (attach s)\\
\qquad = some s := by rfl
\end{minipage}\end{quote}
The entry treats the printed bases and example words separately, as finite lists. It makes no claim about bases outside those lists.

\paragraph{A sound rule.} When \bnword{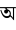} (\textit{a}) or \bnword{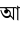} (\textit{\={a}}) meets \bnword{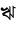} (\textit{\d{r}}), the result is \textit{ar}, and the \textit{r} is written as a mark called \textit{reph} on the next letter. A familiar case is \bnword{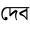} (\textit{deba}) + \bnword{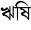} (\textit{\d{r}\d{s}i}) $\rightarrow$ \bnword{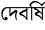} (\textit{debar\d{s}i}, `divine sage'). The theorem characterizes the local attachment in both directions. The full spelling here illustrates the rule and lies outside the proof.

\paragraph{A classification.} The theorem says that every Bengali count noun or pronoun use has exactly one number. But the input already says whether the use is plural. The theorem sorts words by number. It does not find the number of a new word.

In all three cases the proof is complete, and the limits come from the definitions. A reader has to see both.

\section{Experimental Setup}
\label{sec:setup}

\begin{figure*}[t]
\centering
\includegraphics[width=\textwidth]{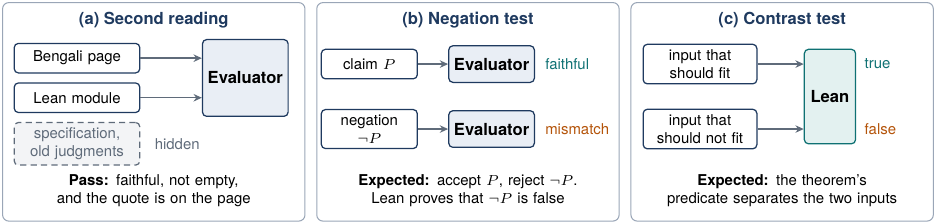}
\caption{Three probes of correspondence and predicate behaviour. The first two use the evaluator. In the third, the evaluator proposes the inputs and Lean decides.}
\label{fig:experiments}
\end{figure*}

Table~\ref{tab:setup} lists the experiments. All of them use the frozen collection. Figure~\ref{fig:experiments} shows the three that look at meaning.

\begin{table*}[t]
\centering\small
\begin{tabular*}{\textwidth}{@{\extracolsep{\fill}}llrll@{}}
\toprule
RQ & Experiment & Entries & What is done & Who decides \\
\midrule
1 & Fresh compile & 2,098 & compile every module again & Lean 4.19.0 \\
1 & Proof audit & 1,953 & list the axioms behind both proofs & Lean 4.19.0 \\
2 & Second reading & 2,098 & compare the page with the Lean code & evaluator \\
2 & Negation test & 100 & judge a claim and its negation separately & evaluator \\
3 & Contrast test & 226 & test one input that should fit and one that should not & Lean 4.19.0 \\
\bottomrule
\end{tabular*}
\caption{Experiments. The evaluator is a language model. Lean checks the specified proof obligations.}
\label{tab:setup}
\end{table*}

\paragraph{Second reading.} Each fresh session receives the reconstructed page, target quotation, title and selected Lean module. The evaluator does not see the specification, the earlier judgments or the revision history. It labels the match as \textit{faithful}, \textit{partial}, \textit{mismatch} or \textit{uncertain}. An entry passes when three conditions hold: the label is faithful, the claim is not empty, and a supporting quote of at least six characters is found on the page.\footnote{We compare after Unicode NFC normalization and removal of spaces.}

\paragraph{Negation test.} We check whether the evaluator notices a clear error. We sample 100 eligible closed propositions from the accepted entries in seeded random order. We present each claim and its negation separately with the target proof hidden. Lean checks a refutation of each negation using the original theorem.

\paragraph{Contrast test.} Small changes to an input can show what a model or a rule really captures \citep{gardner2020contrast,warstadt2020blimp}. We apply this idea to theorems. We use all 113 accepted theorems that a syntax check flagged as possibly trivial, and 113 random others as controls.

\section{Results}
\label{sec:results}

\subsection{RQ1: How Many Entries Compile?}

\begin{figure}[t]
\centering
\includegraphics[width=\linewidth]{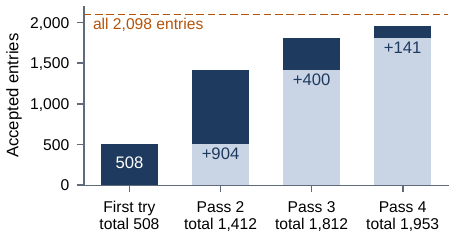}
\caption{Accepted entries after each construction pass. Most were accepted in a later pass. Dark parts are newly accepted.}
\label{fig:growth}
\end{figure}

All 2,098 modules compile in the fresh run. During construction, 1,953 of them were accepted. Figure~\ref{fig:growth} shows that this took several passes. Only 508 entries were accepted at the first try. An entry that is tried many times has many chances to be accepted. A separate reading is therefore needed.

Table~\ref{tab:axioms} shows what the proofs depend on. No accepted proof uses \entry{sorryAx}, the axiom Lean adds when a proof is left unfinished. Of the 1,953 entries, 700 use no axioms. The rest use only Lean's three standard axioms.

\begin{table}[t]
\centering\small
\begin{tabular*}{\linewidth}{@{\extracolsep{\fill}}lrrr@{}}
\toprule
Axioms used & \ext & \core & Kept \\
\midrule
None & 700 & 391 & 55.9\% \\
\entry{propext} & 950 & 591 & 62.2\% \\
\entry{Quot.sound} & 2 & 1 & 50.0\% \\
Both of these & 250 & 151 & 60.4\% \\
All three & 51 & 13 & 25.5\% \\
\midrule
All & 1,953 & 1,147 & 58.7\% \\
\bottomrule
\end{tabular*}
\caption{Combined dependencies of the main claim and witness. The third axiom is \entry{Classical.choice}. Kept gives the share passing the second reading.}
\label{tab:axioms}
\end{table}

\subsection{RQ2: Does a Second Reading Agree?}

\begin{figure*}[t]
\centering
\includegraphics[width=\textwidth]{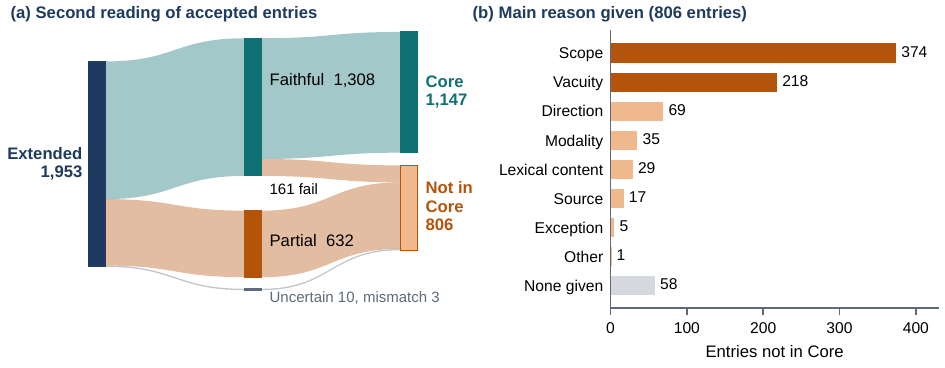}
\caption{(a) Of 1,953 accepted entries, 1,147 pass the second reading. The 161 that fail were called faithful, but the claim was empty or the quote was not found. (b) The evaluator's diagnosis for each accepted entry outside \core{}. Scope means that the theorem and the passage cover different cases.}
\label{fig:second}
\end{figure*}

Figure~\ref{fig:second} shows the main result. The second reading keeps 1,147 of the 1,953 accepted entries.

The evaluator labels three of the 1,953 accepted entries as mismatches. Of the 645 entries that lose the faithful label, 632 are partial. The most common reason is scope. The next is vacuity, where the theorem is true but says almost nothing. Together these two reasons cover 592 of the 806 accepted entries outside \core{}. The evaluator can also be wrong about the reason.

\begin{figure}[t]
\centering
\includegraphics[width=\linewidth]{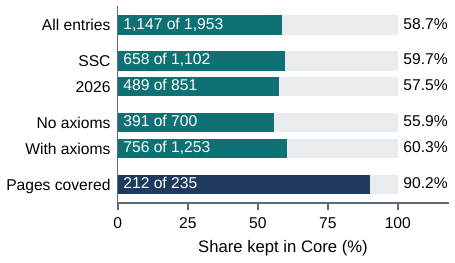}
\caption{What \core{} keeps from \ext{}. The rate is close for both books, and with or without axioms. Most pages are still covered.}
\label{fig:kept}
\end{figure}

Figure~\ref{fig:kept} breaks this down. The two books give similar rates, so the loss does not come from one book. It is also spread over the pages. \core{} drops 41\% of the accepted entries but still covers 90\% of the pages.

The figure also shows that a proof without axioms is not a better reading of the textbook. Filtering for such proofs would remove 756 entries that pass the second reading.

\begin{figure}[t]
\centering
\includegraphics[width=\linewidth]{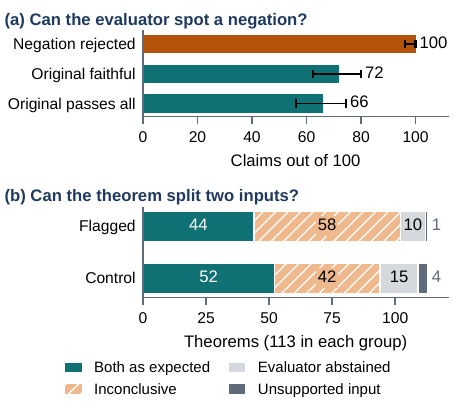}
\caption{(a) Negation test on 100 claims. Error bars are 95\% Wilson intervals. (b) Contrast test on 226 theorems. Inconclusive means that Lean could not settle at least one of the two inputs.}
\label{fig:tests}
\end{figure}

\paragraph{Can we trust the evaluator?} Figure~\ref{fig:tests}a isolates sensitivity to explicit negation. The evaluator rejected all 100 negations. It called 72 of the 100 original claims faithful, and 66 passed every check. Thus 66 pairs had both the desired control acceptance and negation rejection. This test does not tell us whether it notices smaller errors, such as a missing exception.

\subsection{RQ3: Can the Theorems Tell Examples Apart?}

Lean established both expected outcomes for 96 of 226 selected predicates (Figure~\ref{fig:tests}b). These predicates distinguish the proposed inputs. The input labels themselves are generated. Another 100 pairs were inconclusive. The evaluator abstained on 25 entries and five used unsupported inputs.

Both checks succeeded for 44 of 113 flagged entries and 52 of 113 controls. A theorem that looks trivial from its syntax can still separate two inputs.

\section{Discussion}
\label{sec:discussion}

\subsection{A True Theorem Can Miss the Passage}

Entry \entry{2026-35-7} shows how a partial entry looks. The passage gives two words with the prefix \bnword{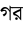} (\textit{gara}). It links \bnword{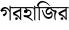} (\textit{garah\={a}jir}, `absent') to the sense `opposite', and \bnword{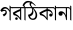} (\textit{gara\d{t}hik\={a}n\={a}}, `wrong address') to the sense `different'. The semantic part of the main theorem requires only that the reading be one of the two senses.

\begin{figure}[t]
\centering
\includegraphics[width=\linewidth]{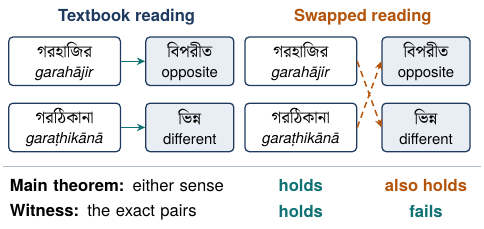}
\caption{Entry \entry{2026-35-7}. Swapping the two senses breaks the textbook rule, but the main theorem still holds. Only the witness notices.}
\label{fig:swap}
\end{figure}

Figure~\ref{fig:swap} shows the problem. If we swap the two senses, the theorem is still true, but the textbook rule is now wrong. The witness does record the exact pairs. So the information is in the entry, but not in the theorem that a user would cite.

A useful test is to vary one linguistic association while fixing the others. If the theorem survives the change, it cannot distinguish the two readings.

\subsection{Using the Resource}

The right collection depends on the task. \core{} is the safer choice for examples of Bengali rules in Lean, because two readings support each entry. \ext{} has more entries and a proof audit for each one. \full{} also keeps the rejected entries. The 806 entries between \ext{} and \core{} may be the most useful for studying automatic formalization. Their proofs are correct, and an evaluator has given a reason for doubting most of them.

\subsection{Comparing the Two Books}

Of 360 automatically proposed pairs, 116 link entries from different books (Table~\ref{tab:pairs}). Most received labels indicating equivalence or a difference in generality. Five were flagged as possible conflicts. The entries use local definitions, so testing those five cases in Lean would require explicit mappings between their domains (Appendix~\ref{app:compare}).

\begin{table}[t]
\centering\small
\begin{tabular*}{\linewidth}{@{\extracolsep{\fill}}lrr@{}}
\toprule
Relation between the two entries & All & Both in \core \\
\midrule
One is more general & 41 & 14 \\
Same claim & 33 & 16 \\
Partial overlap & 24 & 6 \\
Unrelated & 13 & 1 \\
Possible conflict & 5 & 3 \\
\midrule
Total pairs & 116 & 40 \\
\bottomrule
\end{tabular*}
\caption{Automated labels for pairs of entries from different books. The pairs were chosen for comparison, so the shares do not estimate how often the books disagree.}
\label{tab:pairs}
\end{table}

\section{Conclusion}

BanglaGram provides 2,098 individually checkable Lean~4 modules linked to Bengali grammar passages. Of the 1,953 entries accepted during construction, 1,147 also passed a second automated assessment of correspondence. Partial matches accounted for 632 of the 806 exclusions at this stage. A theorem about a string operation, for example, can leave the conditions on its lexical use unspecified.

A formal grammar resource should therefore publish more than its proofs. For each theorem, it should say which words it covers, what information it takes as input and what it leaves out. A next step is to formalize mappings between the local definitions used by different entries and test whether related rules entail one another.

\section*{Limitations}

\paragraph{No human judgments.} All judgments of meaning are automated. Both readings use the same model family, so they can make the same mistake. Membership in \core{} means that two automated readings agree. It does not mean that a Bengali speaker agrees.

\paragraph{Page text.} The evaluator reads the rebuilt page, not the scan. OCR errors in a vowel sign or a conjunct can change a rule. We have not measured transcription accuracy.

\paragraph{Coverage.} The entries come from two textbooks. They describe the rules taught in those books. They do not cover regional, historical or spoken Bengali, and we do not measure how much of Bengali grammar they include.

\paragraph{Separate entries.} Each entry is checked alone. We have not shown that the entries are consistent with each other.

\paragraph{Test samples.} The negation and contrast tests use selected entries. They do not estimate an error rate for the whole collection.

\section*{Ethical Considerations}

\paragraph{Copyright.} The textbooks are not part of the resource. We leave out the books and the full page text. The entries contain short excerpts. The research archive is private. Redistribution rights for the excerpts have not been established.

\paragraph{Misuse.} The words ``machine-checked'' can suggest more than we show. The proofs do not make a textbook rule correct, and the resource should not be used to judge how people speak or write Bengali.

\section*{Use of AI Tools}
Generative AI assisted with page reconstruction, rule extraction, specification and Lean code generation, automated correspondence judgments and experiment scripts. ChatGPT and Codex assisted with literature search, initial drafting across all sections and manuscript revision. Lean~4 checked the proof terms. All correspondence judgments were automated. Appendix~\ref{app:models} describes the recorded model configurations.

\bibliography{references}

\appendix

\section{Construction and Compilation}
\label{app:construction}

Table~\ref{tab:accounting} gives the counts behind Figure~\ref{fig:growth}. The passes worked on different subsets, so their acceptance rates should not be compared. Of the 145 entries that were never accepted, 128 are waiting for another assessment and 17 are blocked.

For the fresh compile, we checked the digest of each source file and compiled all 2,098 modules on Linux x86-64 with eight parallel workers. Every module finished without an error. This includes the 145 entries that were not accepted. For the audit, 1,770 entries were matched to an earlier audit by digest, and 183 were checked separately.

\begin{table}[ht]
\centering\small
\begin{tabular*}{\linewidth}{@{\extracolsep{\fill}}lr@{}}
\toprule
Step & Entries \\
\midrule
Candidates considered & 2,121 \\
\quad not enough evidence & 23 \\
Entries with a formal statement & 2,098 \\
\midrule
First judgment: faithful & 508 \\
First judgment: partial & 737 \\
First judgment: mismatch & 821 \\
First judgment: uncertain & 32 \\
\midrule
Accepted in pass 2 & 904 \\
Accepted in pass 3 & 400 \\
Accepted in pass 4 & 141 \\
\midrule
Accepted in total & 1,953 \\
\bottomrule
\end{tabular*}
\caption{Counts during construction.}
\label{tab:accounting}
\end{table}

\section{Second Reading in Full}
\label{app:second}

Table~\ref{tab:blind} includes the entries that were not accepted during construction. For these, the evaluator saw the latest module available. Thirty-one of them pass the second reading. We leave them out of \core{}, because \core{} requires both readings. Among the 1,308 accepted and faithful entries, 103 were called empty, 68 failed the quote check, and 10 failed both. This gives the 161 entries that fail in Figure~\ref{fig:second}.

\begin{table}[ht]
\centering\small
\begin{tabular*}{\linewidth}{@{\extracolsep{\fill}}lrr@{}}
\toprule
Second reading & Accepted & Not accepted \\
\midrule
Faithful & 1,308 & 42 \\
Partial & 632 & 89 \\
Mismatch & 3 & 2 \\
Uncertain & 10 & 12 \\
\midrule
Total & 1,953 & 145 \\
\midrule
Pass all checks & 1,147 & 31 \\
\bottomrule
\end{tabular*}
\caption{Second reading for all 2,098 entries. The last row is part of the faithful row.}
\label{tab:blind}
\end{table}

\section{Construction Diagnostic}
\label{app:feedback}

We also asked whether the evaluator's comments help to repair a rejected entry. We took 80 entries first judged partial or mismatch. Each was rewritten once with the comments and once without. Lean checked both versions, and the evaluator judged those that compiled. Table~\ref{tab:feedback} shows the result. We found no clear benefit from the comments (exact McNemar test, two-sided, $p=0.345$). The test is exploratory, small, and assumes that the pairs are independent. Entries from the same page may not be.

\begin{table}[ht]
\centering\small
\begin{tabular*}{\linewidth}{@{\extracolsep{\fill}}lrrr@{}}
\toprule
 & \multicolumn{2}{c}{Without comments} & \\
\cmidrule(lr){2-3}
With comments & pass & fail & Total \\
\midrule
pass & 17 & 11 & 28 \\
fail & 17 & 35 & 52 \\
\midrule
Total & 34 & 46 & 80 \\
\bottomrule
\end{tabular*}
\caption{Repair of 80 rejected entries with and without the evaluator's comments.}
\label{tab:feedback}
\end{table}

\section{Comparing Two Entries}
\label{app:compare}

Suppose one entry states a property $F$ on a domain $D$, and another states $G$ on $D'$. To compare them, we need a shared domain $U$ and maps $f:U\to D$ and $g:U\to D'$. To show that the first claim implies the second, we would have to prove
\[
 \forall u\in U,\quad F(f(u))\rightarrow G(g(u)).
\]
An input $u$ satisfying $F(f(u))$ but falsifying $G(g(u))$ would refute this implication. Establishing a contradiction between rules would additionally require showing that they impose incompatible requirements on the same case under shared assumptions. The pair labels in Table~\ref{tab:pairs} supply neither the mappings nor such a demonstration.

\section{Models}
\label{app:models}

Table~\ref{tab:models} lists the models named in the scripts. The records do not fix an exact model version for every judgment. We keep the outputs, so the analysis can be repeated without calling the models again.

\begin{table}[ht]
\centering\small
\begin{tabular*}{\linewidth}{@{\extracolsep{\fill}}ll@{}}
\toprule
Step & Model \\
\midrule
Page text & GPT-5.4 \\
Specification, first 150 & GPT-5.4, GPT-6.3 Astra \\
Specification, next 1,971 & GPT-5.4 mini \\
Proofs and evaluation & Codex sessions \\
\bottomrule
\end{tabular*}
\caption{Models named in the scripts.}
\label{tab:models}
\end{table}

\section{Reproducing the Counts}
\label{app:repro}

The following Python code reconstructs the three collections from the project index. It requires access to the private snapshot.
\begin{quote}\begin{minipage}{\linewidth}\small\ttfamily\raggedright
import json\\
with open("data/index.jsonl",\\
\qquad encoding="utf-8") as f:\\
\quad U = [json.loads(s) for s in f]\\
E = [r for r in U if r["accepted"]]\\
C = [r for r in E\\
\qquad if r["blind"]["accepted"]]\\
assert len(U) == 2098\\
assert len(E) == 1953\\
assert len(C) == 1147
\end{minipage}\end{quote}
To inspect one proof, use Lean~4.19.0 and run:
\begin{quote}\small\ttfamily\raggedright
lean lean/ssc-85-7/Rule.lean
\end{quote}
To list its axioms, add this line to a copy of the file, and do the same for \entry{witness}:
\begin{quote}\small\ttfamily\raggedright
\#print axioms BG\_ssc\_85\_7.main\_claim
\end{quote}
Studies that train on the data should keep entries from the same page in the same split.

\end{document}